\documentclass[10pt,a4paper]{article}
\usepackage[T1]{fontenc}
\usepackage[utf8]{inputenc}
\usepackage[numbers]{natbib}
\usepackage{amsmath,amssymb}
\usepackage{graphicx,xcolor,tabularx,booktabs,multirow}
\usepackage[hidelinks]{hyperref}
\usepackage{reportstyle}

\newcommand{\shorttitle}{Generalization Under Imperfect Geometry}
\newcommand{\subtitle}{An Empirical Study of LLM-Based Robot Coding Agents}
\newcommand{\authorsplain}{Qingxiang Zhu, Junjie Lu, Chuheng Zhang, Yaowei Zheng, Chonghan Liu, Baorui Ma, Ge Zhang}
\hypersetup{bookmarksnumbered=true,pdftitle={\shorttitle: \subtitle},pdfauthor={\authorsplain},pdflang={en}}
\begin{document}
\pdfbookmark[0]{\shorttitle}{title}
\beginreport

\person[.245]{Qingxiang Zhu}{Robot-X Team}{QingxiangZhu0618@126.com}\hfill%
\person[.205]{Junjie Lu}{Robot-X Team}{lux17999@gmail.com}\hfill%
\person{Chuheng Zhang}{Robot-X Team}{zhangchuheng123@live.com}\hfill%
\person[.223]{Yaowei Zheng}{LlamaFactory}{hoshihiyouga@gmail.com}

\person[.365]{Chonghan Liu}{University of California, Los Angeles}{khazzz1c@gmail.com}\hfill%
\person[.33]{Baorui Ma}{Scalabot}{mabaorui2014@gmail.com}\hfill%
\person[.223]{Ge Zhang}{Tokenwave.AI}{ge.zhang@tokenwave.ai}

{\fontsize{9.5bp}{12bp}\selectfont
\textbf{Project blog}\quad\urlstyle{same}\url{https://qingxiangzhu0618.github.io/Geometry-robustness-blog/}\par}

\begin{summarytext}
Code-based robot-use agents (RUAs) have achieved high success rates on manipulation benchmarks ranging from tabletop grasping to complex kitchen tasks. Humans continuously adjust their reach by observing their hands as they approach an object. In contrast, many RUAs rely on grasp points computed from depth measurements and camera calibration, making them vulnerable to sensor errors and degraded visual inputs in real-world settings. In this work, we investigate the robustness of GPT-based RUAs to unreliable spatial information in simulated manipulation tasks. We find that these agents can successfully complete tasks even when target coordinates are missing or systematically biased. Across all four levels of camera translation bias, models with higher clean success rates also achieved higher success rates under bias. Both Astra models outperformed SOL, especially at the largest offset. At reduced image resolutions, GPT 6.2 Astra retains much of its performance. Our analysis suggests that this robustness may stem from a strategy of approaching targets through shorter, incremental movements, allowing the agent to observe the gripper more frequently and correct its trajectory through visual feedback.
\end{summarytext}

\keywords{Robot-use agents, LLM-based robot coding agents, Geometric robustness, Visual~feedback, Observation~resolution.}

\section{Introduction}

Robot-use agents (RUAs) built on language models can write code to manipulate objects across a range of environments, often relying on camera images and geometric measurements to decide where to move~\citep{R6,R37}. However, an error in camera calibration can shift the estimated grasp point, and lower-resolution images can make that error harder to detect. Yet the GPT-based agents we tested \textbf{could still complete familiar tasks even when their tools consistently misreported target positions}. How do they retain that ability when the spatial information they rely on~becomes~unreliable?

Because a reach unfolds over time, an agent can revise its initial estimate as the gripper approaches the object. Even when tools report a biased target position or an incorrect camera orientation, the image can still show where the gripper is relative to the object. When target coordinates were unavailable, GPT-6.2 Astra \textbf{made more decisions per task and moved shorter distances between decisions}. Lowering image resolution on RoboCasa produced a similar pattern. Each additional decision gives the agent another opportunity to observe the gripper and adjust its reach---\textbf{a visual correction loop that may help explain its tolerance to errors in the initial grasp point}.

\begingroup
\setlength{\parskip}{8bp plus 1bp minus 1bp}
\setlength{\baselineskip}{14.15bp}
\Needspace{7\baselineskip}
\question{RQ1. How much task performance survives an error in spatial information?}

We tested the agents with Composer, which extends the HexaShell scaffold. In a call such as {\small\texttt{robot.grasp\_lift(xyz, approach=0.07, lift=0.09)}}, the model supplies the closure position and can set how far the gripper approaches and lifts. We varied the information available for choosing that position and measured success on the same tasks and initial states. Figure~\ref{fig:overview} also reports token use and simulator steps, so a change in the cost of completing a task is visible even when the success rate holds steady.

Removing the geometry tools left Astra~6.2 with RGB images and proprioception. It completed 175 of 200 LIBERO-PRO tasks, compared with 184 with full geometry. We also tested position and angle errors separately. For the translation test, we added the same world-frame offset (about 7--80~mm) to the position reported for every camera throughout each episode. This shifted the coordinates of every point localized through the camera tools. At the largest shifts on 12 LIBERO-PRO tasks, Astra~6.2, Astra~6.0, and SOL completed 33, 31, and 18 of 36 trials, respectively. For the angle test we rotated the reported calibration of the wrist and external cameras while preserving the rendered views. On the same 12 tasks, the three models together completed 33/36 trials at 0\textdegree{}, 32/36 at 1\textdegree{}, and 25/36 at 5\textdegree{}. A separate RoboCasa comparison tested how much image detail matters: reducing both RGB and depth resolution from 512 to 224 pixels lowered Astra~6.2's success rate by 5.22~percentage~points.

\question{RQ2. Could shorter movements and more frequent feedback help~explain~this~robustness?}

People can adjust a reach mid-motion rather than committing blindly to an initial plan. When Saunders and Knill shifted the visual marker representing a participant's fingertip, the participant corrected the reach before reaching the target~\citep{R11}. Coding agents have a similar opportunity between steps---such as in PyRUA-Lean, where a Python cell can request a new observation, check a movement, and retry it~\citep{R38}. Crucially, when those checks happen matters: a view of the gripper or fingers approaching the object can still guide a successful grasp even when earlier spatial estimates~are~off.

Our findings reveal a pattern that parallels this human behavior. When faced with the spatial errors and visual noise described above---such as missing or biased coordinates, inaccurate orientations, or lower-resolution images---GPT-based agents do not rely blindly on their initial estimate. Instead, they tend to take shorter movements and seek more frequent visual feedback, allowing them to observe the gripper and correct their trajectory as they close in on the target.

Quantitative trajectory analyses confirm where this extra effort occurs. On 200 paired LIBERO-PRO tasks, removing explicit geometry shortened GPT-6.2 Astra's mean gripper path per motion-producing code cell from 27.6 to 14.9~cm, while increasing its mean decision count from 7.7 to 11.1 per task. Similarly, on five matched tasks with large target shifts, about 87\% of the extra simulator steps occurred before visual confirmation that the object was held or lifted. On the matched RoboCasa tasks, the model also made more decisions at lower image resolution, with a slightly shorter mean path per code cell. Together, these trajectories place the extra work squarely during the reach.

With an updated view after a 30~mm target shift, Astra~6.2 and SOL~6.1 adjusted their next movement in the direction of the shift on all three tasks (Section~\ref{sec:feedback}).
\par\endgroup

\reportbreak

\begin{paperfigure}
  \includegraphics[width=.927\linewidth]{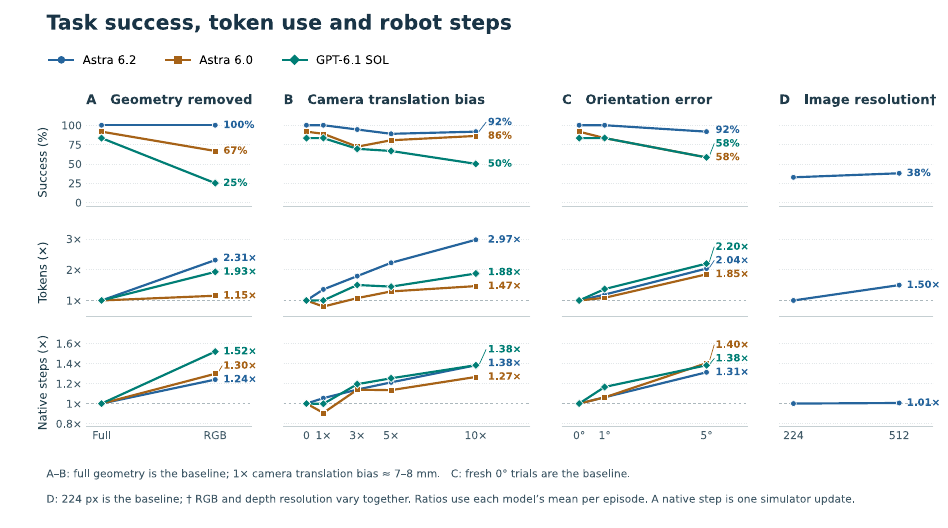}\par
  \caption{Rows show task success, mean tokens per episode, and mean native steps per episode. Tokens and steps are expressed relative to each model's baseline. A and B use the same 12 LIBERO-PRO tasks and a full-geometry baseline. In B, 1\texttimes{} is about 7--8 mm, with three directions per task at each nonzero offset. C uses the same 12 LIBERO-PRO tasks, one trial per model and angle, with fresh 0\textdegree{} trials as the baseline. D compares 224 and 512 pixels on 316 RoboCasa tasks, twice per task and resolution, using 224 pixels as the baseline. RGB and depth resolution change together.}\label{fig:overview}
\end{paperfigure}

{\small \textbf{Models and tasks.} Both geometric-error studies use Astra~6.2, Astra~6.0, and GPT-6.1 SOL. The 604-task full/RGB-only comparison and the RoboCasa resolution study use Astra~6.2. Model names follow the identifiers in the run logs. We fixed the simulator task lists before evaluation.\par}

\section{System and Interventions}

At each turn, the model reads the observations and writes a Python cell. The controller executes the requested movements and returns feedback. We fixed the Composer scaffold version for each~study. Appendix~\ref{app:composer} lists the observation and motion tools available in each condition.

\subsection{Accessible information}

\begin{reporttable}{1}{Information and controls in each geometry condition.}
\renewcommand{\arraystretch}{1.04}
  \begin{tabularx}{\linewidth}{@{}L{.107\linewidth}YYY@{}}
    \toprule
    \thd{Condition} & \thd{Information available to~the~policy} & \thd{Intervention} & \thd{Retained components} \\
    \midrule
    \thd{Full} & RGB, depth, camera intrinsics/extrinsics, projection and triangulation tools, proprioception & Reference condition & Action tools, controller, registered task initialization \\
    \addlinespace[5pt]
    \thd{RGB-only} & RGB and robot position, orientation, gripper state, and related proprioception & Remove depth and \texttt{camera}, \texttt{to\_world}, \texttt{project\_points}, and \texttt{triangulate} & Primitive and composite actions, contact-observation mechanism, native action budgets \\
    \addlinespace[5pt]
    \thd{Geometric noise} & Full observations with biased tool estimates & Offset the reported camera translations or rotate the reported camera orientations in separate runs & Rendered images, depth, robot state, controller, and success criteria \\
    \bottomrule
  \end{tabularx}
\end{reporttable}

In the RGB-only condition, the model sees the object in RGB images and reads the measured pose of the gripper. It can issue movement targets in robot or world coordinates. The controller uses proprioception, and the renderer uses its internal camera model to generate the images. We remove the model's access to depth, calibration, and projection tools.

\reportbreak

\subsection{Controlled geometric noise}

For each task and noise seed, we draw one offset and keep it fixed for the episode. The offset is $\varepsilon = s \cdot r \cdot u$, with direction u sampled uniformly on the unit sphere and scale s set to 1, 3, 5, or 10. We based the LIBERO reference distance on mean gripper displacement per native step in earlier trajectories. At 1\texttimes{}, we sampled r from 7.02--7.94~mm. The 36 sampled offsets measured 7.03--7.84~mm at 1\texttimes{} and 70.3--78.4~mm at 10\texttimes{}.

In the camera translation bias condition, each camera capture starts from the current camera-to-world transform. We add the same fixed world-frame offset to the translation of every reported transform. On every query, any 3D point recovered from an image therefore carries that offset, including points on the gripper, the object, and the placement surface. Repeated queries reproduce the same bias. RGB images, depth, proprioception, and commands passed to the controller keep their original values. All three models receive the same offset vectors at each noise level. The cameras retain their original views, so two views can agree on a displaced target and pass a triangulation check. A later image may show the gripper missing the object. The trajectories record the subsequent movements. When the model first recognized an error remains an open question.

In the orientation noise condition, we apply a fixed rotational offset to each camera's reported pose about its center, with the rotation axis chosen in local coordinates for each camera and task. We render both RGB and depth images using the ground-truth camera pose.

\subsection{Turns, cells, and native steps}

A \textbf{turn} is one model decision. The model writes a \textbf{Python cell}, which may call several tools. A \textbf{native step} is one simulator update. A single grasp can take many native steps.

We report success, model turns, tokens, and native steps per episode. Figure~\ref{fig:overview} includes both successful and failed episodes in its averages. For each native step, we measure displacement between consecutive gripper positions. Summing those distances within a cell gives its path length.

\section{Experiments}

\subsection{Study design and task coverage}

Within each study we run the same tasks under paired conditions. The trajectory analysis uses the recorded episodes from the geometry and resolution studies.

\begin{reporttable}{2}{Task coverage and trial counts by study.}
\renewcommand{\arraystretch}{1.09}
  \begin{tabularx}{\linewidth}{@{}L{.29\linewidth}Y@{}}
    \toprule
    \thd{Study} & \thd{Matched tasks and trials} \\
    \midrule
    Full geometry vs. RGB-only & \textbf{604 tasks} on three benchmarks, once per condition (1,208 episodes) \\
    \addlinespace[3bp]
    Camera translation bias & \textbf{12 LIBERO tasks} $\times$ 3 models; three directions per nonzero level (504 episodes including full and RGB-only) \\
    \addlinespace[3bp]
    Camera orientation & \textbf{12 matched LIBERO-PRO tasks} $\times$ 3 models $\times$ 3 angles (0\textdegree{}, 1\textdegree{}, 5\textdegree{}), one trial per combination \\
    \addlinespace[3bp]
    RoboCasa resolution\textsuperscript{\dag} & \textbf{316 tasks} $\times$ 2 resolutions $\times$ 2 repetitions (1,264 episodes) \\
    \addlinespace[3bp]
    Grasp trajectory analysis & Astra~6.2 on the same \textbf{five LIBERO tasks} across geometry conditions \\
    \addlinespace[3bp]
    Visual feedback (Section~\ref{sec:feedback}) & \textbf{3 LIBERO-PRO tasks} $\times$ 2 models, each with left and right target shifts and updated or earlier images \\
    \bottomrule
  \end{tabularx}
  \tablenote{\textsuperscript{\dag} The RoboCasa study varies RGB and depth resolution together (224 vs. 512 pixels).}
\end{reporttable}

\reportbreak

Our local catalogs contain 200 LIBERO-PRO tasks derived from LIBERO~\citep{R7,R8}, 316 RoboCasa tasks~\citep{R9}, and 88 VLABench tasks~\citep{R10}. The RoboCasa catalog covers fixed-base manipulation and excludes navigation. The full RoboCasa365 benchmark contains 365 tasks~\citep{R39}, and its official multitask leaderboard evaluates 50 target tasks~\citep{R40}.

\subsection{Task performance without explicit geometry}\label{sec:rgb}

\begin{reporttable}{3}{Astra 6.2 success and token use with and without explicit camera geometry. Bold marks the higher success rate within each pair, including ties.}
\numericformat
  \begin{tabular}{F{.152}C{.196}C{.196}C{.213}C{.243}}
    \toprule
    \thd{Benchmark} & \thd{Full} & \thd{RGB-only} & \thd{RGB-only $-$ Full (pp)} & \thd{RGB-only token change} \\
    \midrule
    LIBERO-PRO & 184/200 = \textbf{92.0\%} & 175/200 = 87.5\% & $-$4.50 & +71.1\% \\
    RoboCasa & 112/316 = \textbf{35.44\%} & 92/316 = 29.11\% & $-$6.33 & \phantom{0}+4.0\% \\
    VLABench & 52/88 = \textbf{59.09\%} & 52/88 = \textbf{59.09\%} & \phantom{$-$}0.00 & +21.1\% \\
    \bottomrule
  \end{tabular}
\end{reporttable}

Removing explicit geometry reduced Astra~6.2's success rate by 4.50 percentage points on \mbox{LIBERO-PRO} and 6.33 points on RoboCasa. VLABench yielded 52 successes in 88 trials under either condition. Token use rose on all three benchmarks, including a 21.1\% increase on VLABench.

On a separate set of 12 matched LIBERO-PRO tasks (Figure~\ref{fig:overview}A), Astra~6.2 completed all 12 tasks with either input. Removing explicit geometry reduced Astra~6.0's success count from 11 to 8 and SOL's from 10 to 3. All three models took more simulator steps per episode on average: 164.3 to 203.8 for Astra~6.2, 198.4 to 257.5 for Astra~6.0, and 199.2 to 302.7 for SOL. Even Astra~6.2 used 24\% more steps to maintain its success rate.

These results suggest that the Astra models relied less on explicit target coordinates than SOL did on these tasks. Yet when explicit target coordinates were removed, both Astra models and SOL took more simulator steps (Figure~\ref{fig:overview}A) and used more tokens (Figure~\ref{fig:translation}B) per episode on average. One hypothesis is that larger models estimate target positions more accurately from images, recover more effectively from an inaccurate reach, or both. Testing the role of model size requires a controlled comparison (Section~\ref{sec:future}).

\subsection{Task performance under geometric noise}

\begin{paperfigure}
  \includegraphics[width=.96\linewidth]{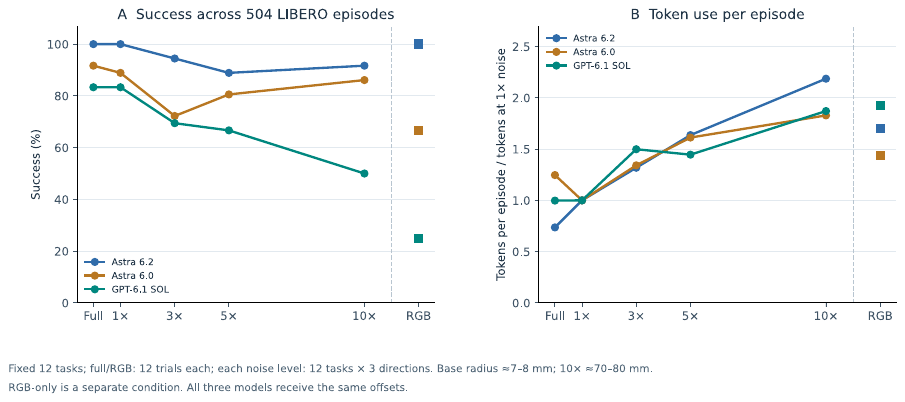}\par
  \caption{Success and token use on the same 12 LIBERO tasks. Each model runs each task once with full geometry and once with RGB-only input. Each noise level uses three offset directions per task (36 trials per model). Panel B shows mean total tokens per episode relative to each model's mean at 1\texttimes{} noise. The RGB-only condition is~plotted~separately.}\label{fig:translation}
\end{paperfigure}

\reportbreak

\begin{reporttable}{4}{Success counts by model, camera translation bias, and input condition on 12 LIBERO tasks. Bold marks success counts at the largest bias (10\texttimes{}).}
\numericformat
  \begin{tabular}{F{.2}C{.145}C{.175}*{4}{C{.12}}}
    \toprule
    \thd{Model} & \thd{Full /12} & \thd{RGB-only /12} & \thd{1\texttimes{} /36} & \thd{3\texttimes{} /36} & \thd{5\texttimes{} /36} & \thd{10\texttimes{} /36} \\
    \midrule
    Astra~6.2 & 12 & 12 & 36 & 34 & 32 & \textbf{33} \\
    Astra~6.0 & 11 & \phantom{0}8 & 32 & 26 & 29 & \textbf{31} \\
    GPT-6.1~SOL & 10 & \phantom{0}3 & 30 & 25 & 24 & \textbf{18} \\
    \bottomrule
  \end{tabular}
\end{reporttable}

With a 10\texttimes{} camera translation bias (about 70--80~mm), Astra~6.2 completed 33/36 trials, Astra~6.0 completed 31/36, and SOL completed 18/36. On these 12 tasks, just two successes separated the Astra models. We compare models by their absolute success rates at each bias level. At 3\texttimes{} bias, Astra~6.0 completed one more trial than SOL (26/36 versus 25/36), although its success rate fell further from its own clean baseline (19.44 versus 13.89 percentage points).

As the camera translation bias increased from 1\texttimes{} to 10\texttimes{}, mean native steps per episode rose from 173 to 227 for Astra~6.2, from 180 to 251 for Astra~6.0, and from 199 to 275 for SOL (Figure~\ref{fig:overview}B). Token use rose by 118.6\%, 82.8\%, and 87.1\%, respectively. The Astra models had higher absolute success rates than SOL at all four bias levels, while all three models used more tokens and steps at 10\texttimes{} than at 1\texttimes{}. Both Astra models also outperformed SOL when explicit geometry was removed (Section~\ref{sec:rgb}).

\subsubsection{Camera translation bias and camera orientation error on the same tasks}

We compared camera translation bias and camera orientation error on the same 12 LIBERO-PRO tasks, using the same initial states and Composer prompt for all three models. Each model ran each task once at 0\textdegree{}, 1\textdegree{}, and 5\textdegree{}, giving 36 trials per angle. The translation comparison used three offset directions at each nonzero level. Each comparison used its own clean control.

\begin{reporttable}{5}{Successes and total trials on 12 matched LIBERO-PRO tasks. Astra 6.0 exceeds SOL at 10\texttimes{} translation. Both complete 7/12 trials at 5\textdegree{}.}
\numericformat
  \begin{tabular}{F{.20}*{8}{C{.10}}}
    \toprule
    \rowhead{Model} & \grouphead{5}{Translation bias} & \grouphead{3}{Rotation} \\
    \cmidrule(lr){2-6}\cmidrule(lr){7-9}
    & 0~mm & 1\texttimes{} & 3\texttimes{} & 5\texttimes{} & 10\texttimes{} & 0\textdegree{} & 1\textdegree{} & 5\textdegree{} \\
    \midrule
    Astra~6.2 & 12/12 & 36/36 & 34/36 & 32/36 & \textbf{33/36} & 12/12 & 12/12 & \textbf{11/12} \\
    Astra~6.0 & 11/12 & 32/36 & 26/36 & 29/36 & \textbf{31/36} & 11/12 & 10/12 & \textbf{7/12} \\
    GPT-6.1~SOL & 10/12 & 30/36 & 25/36 & 24/36 & \textbf{18/36} & 10/12 & 10/12 & \textbf{7/12} \\
    \bottomrule
  \end{tabular}
\end{reporttable}

\begin{reporttable}{6}{Mean native steps per episode on the same 12 tasks. Each model takes more steps at 1\textdegree{} than at 0\textdegree{}.}
\numericformat
  \begin{tabular}{F{.20}*{2}{C{.25}}*{3}{C{.10}}}
    \toprule
    \rowhead{\shortstack[l]{Mean native steps\\per episode}} & \grouphead{2}{Translation bias} & \grouphead{3}{Rotation} \\
    \cmidrule(lr){2-3}\cmidrule(lr){4-6}
    & 0~mm & 10\texttimes{} & 0\textdegree{} & 1\textdegree{} & 5\textdegree{} \\
    \midrule
    Astra~6.2 & 164.3 & 227.2 & \textbf{163.4} & \textbf{173.7} & 214.5 \\
    Astra~6.0 & 198.4 & 251.2 & \textbf{179.1} & \textbf{190.2} & 251.3 \\
    GPT-6.1~SOL & 199.2 & 275.5 & \textbf{179.7} & \textbf{209.5} & 248.4 \\
    \bottomrule
  \end{tabular}
\end{reporttable}

Across the three models, 0\textdegree{}, 1\textdegree{}, and 5\textdegree{} yielded 33/36, 32/36, and 25/36 successes. Mean simulator steps per trial rose from 174.1 to 191.1 to 238.1, and mean decisions from 8.6 to 9.8 to 13.8. At 1\textdegree{}, the agents averaged 22\% more tokens and 10\% more simulator steps than at 0\textdegree{}, with one fewer successful trial (Figure~\ref{fig:overview}C). At 5\textdegree{}, Astra~6.2 completed 11/12 trials, while Astra~6.0 and SOL each completed 7/12.

\reportbreak

\subsection{Effects of observation resolution}

\begin{paperfigure}
  \includegraphics[width=.573\linewidth]{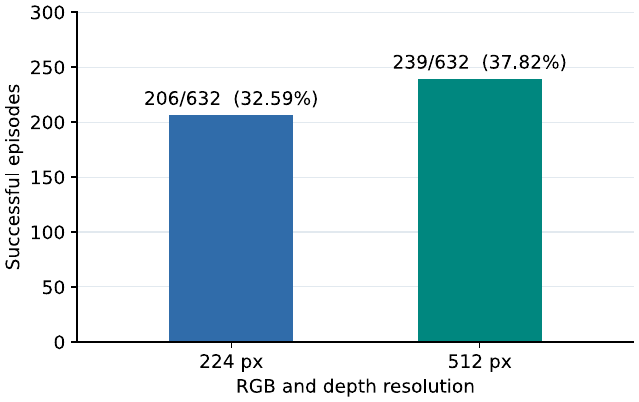}\par
  \caption{RoboCasa successes at 224 and 512 pixels. RGB and depth resolution change together. Each resolution was tested twice on each of 316 tasks.}\label{fig:resolution}
\end{paperfigure}

For each of the 316 RoboCasa tasks, we ran two trials at 224 pixels and two at 512 pixels. RGB and depth resolution changed together. Both settings used the same initial states, prompts, Composer tools, and controller.

\begin{reporttable}{7}{Astra 6.2 performance at two RoboCasa observation resolutions.}
\numericformat
  \begin{tabular}{F{.44}C{.28}C{.28}}
    \toprule
    \thd{Metric} & \thd{224 px} & \thd{512 px} \\
    \midrule
    Successes & 206/632 & 239/632 \\
    Success rate & \textbf{32.59\%} & \textbf{37.82\%} \\
    Reported tokens & 93,420,000 & 140,063,825 \\
    Mean native steps per episode & 1,015.4 & 1,021.3 \\
    \bottomrule
  \end{tabular}
\end{reporttable}

At 512 pixels, Astra~6.2 completed 33 more episodes out of 632, a gain of 5.22 percentage points. Mean native steps per episode rose by 0.6\% (Figure~\ref{fig:overview}D). The model used 49.9\% more tokens and averaged 0.82 fewer decisions per episode. This suggests that finer RGB and depth observations can help Astra~6.2 complete more RoboCasa tasks with roughly the same number of simulator steps per episode, at a higher token cost.

\subsection{How movements and decisions change}\label{sec:motion}

\begin{paperfigure}
  \includegraphics[width=.97\linewidth]{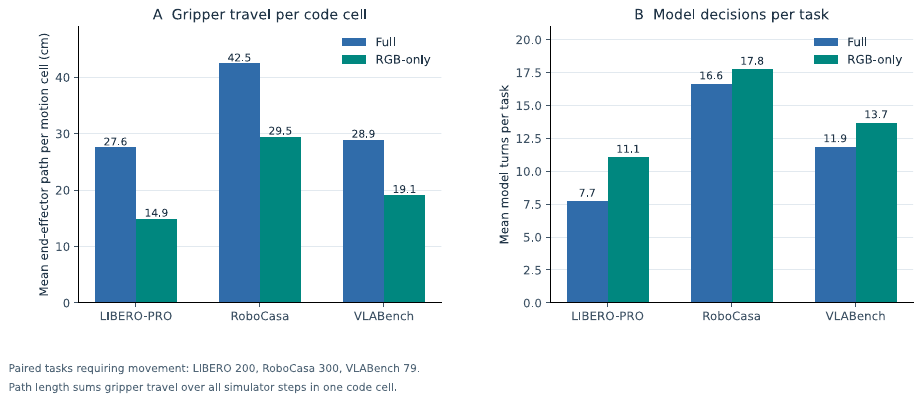}\par
  \caption{Gripper path per motion-producing cell and model turns per task. We include paired trials in which both runs required action at the start and finished normally.}\label{fig:motion}
\end{paperfigure}

\reportbreak

\begin{reporttable}{8}{Movement and decision counts on paired tasks, from full geometry to RGB-only. Bold marks RGB-only path length and decision count.}
\numericformat
  \begin{tabular}{F{.15}C{.13}*{6}{C{.12}}}
    \toprule
    \rowhead{Benchmark} & \rowhead{\shortstack{Eligible\\pairs}} & \grouphead{2}{Path per cell (cm)} & \grouphead{2}{Turns per task} & \grouphead{2}{Native steps per task} \\
    \cmidrule(lr){3-4}\cmidrule(lr){5-6}\cmidrule(lr){7-8}
    & & Full & RGB-only & Full & RGB-only & Full & RGB-only \\
    \midrule
    LIBERO & 200 & 27.6 & \textbf{14.9} & \phantom{0}7.72 & \textbf{11.06} & 179.0 & 210.5 \\
    RoboCasa & 300 & 42.5 & \textbf{29.5} & 16.63 & \textbf{17.75} & 889.5 & 785.1 \\
    VLABench & \phantom{0}79 & 28.9 & \textbf{19.1} & 11.86 & \textbf{13.68} & 124.9 & 134.1 \\
    \bottomrule
  \end{tabular}
\end{reporttable}

With RGB and proprioception alone, Astra~6.2 made more decisions and moved a shorter distance per cell on all three benchmarks. On LIBERO, the average path per cell fell from 27.6 to 14.9~cm. This pattern suggests that when the model relies on images to locate the object, it divides the reach into shorter movements that give it more opportunities to check the gripper's position.

\subsubsection{Grasp trajectory analysis under geometric uncertainty}

On five LIBERO tasks, we marked a saved frame in each trajectory that showed the object held or lifted. We counted native steps before and after that frame, divided each phase into thirds by step count, and measured how far the gripper moved per step in each third.

\begin{paperfigure}
  \includegraphics[width=.97\linewidth]{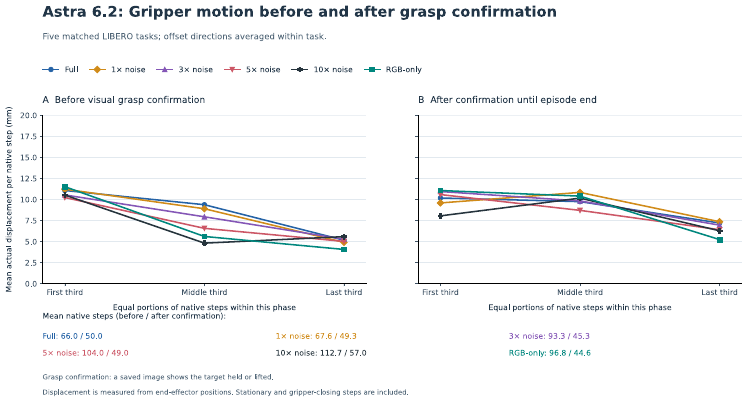}\par
  \caption{Mean gripper displacement per native step before and after visual grasp confirmation. We average the three offset directions within each task and weight the five tasks equally.}\label{fig:grasp}
\end{paperfigure}

\begin{reporttable}{9}{Native steps before and after visual grasp confirmation on five LIBERO tasks. Bold compares the steps before confirmation under full geometry and 10\texttimes{} bias.}
\numericformat
  \begin{tabular}{F{.21}C{.4}C{.39}}
    \toprule
    \thd{Condition} & \thd{Mean steps before confirmation} & \thd{Mean steps after confirmation} \\
    \midrule
    Full & \phantom{0}\textbf{66.0} & 50.0 \\
    1\texttimes{} & \phantom{0}67.6 & 49.3 \\
    3\texttimes{} & \phantom{0}93.3 & 45.3 \\
    5\texttimes{} & 104.0 & 49.0 \\
    10\texttimes{} & \textbf{112.7} & 57.0 \\
    RGB-only & \phantom{0}96.8 & 44.6 \\
    \bottomrule
  \end{tabular}
\end{reporttable}

\reportbreak

\begin{discussiontext}
  At offsets of 1\texttimes{}, 3\texttimes{}, 5\texttimes{}, and 10\texttimes{}, Astra~6.2 averaged 67.6, 93.3, 104.0, and 112.7 steps before grasp confirmation. During the middle third of that phase, the gripper moved 8.90, 7.94, 6.57, and 4.81~mm per step, respectively. Relative to clean geometry, about 87\% of the extra steps at 10\texttimes{} occurred before grasp confirmation. On these five tasks, the combination of more steps and less travel per step suggests a more gradual approach to the object as the position bias increased.

\subsubsection{Movement at lower observation resolution}

We compare trajectories from the same task and initialization at 224 and 512 pixels. Both repetitions must require action and provide a complete trajectory at both resolutions. The analysis covers 293 RoboCasa tasks (586 paired trials). We average repetitions within each task and give each~task~equal~weight.

\begin{reporttable}{10}{Paired RoboCasa trajectories at 224 and 512 pixels. The model made more decisions at 224 pixels.}
\numericformat
  \begin{tabular}{F{.18}*{2}{C{.09}}*{2}{C{.104}}*{2}{C{.12}}*{2}{C{.096}}}
    \toprule
    \addlinespace[4bp]
    \multirow{2}{*}{\thd{\shortstack[l]{Composer\\setting\textsuperscript{\dag}}}} & \grouphead{2}{\shortstack{Sample\\size}} & \grouphead{2}{\shortstack{Mean path per\\motion cell (cm)}} & \grouphead{2}{\shortstack{Mean native-step\\displacement (mm)}} & \grouphead{2}{\shortstack{Model turns\\per episode}} \\
    \cmidrule(lr){2-3}\cmidrule(lr){4-5}\cmidrule(lr){6-7}\cmidrule(lr){8-9}
    & Tasks & Pairs & 224 px & 512 px & 224 px & 512 px & 224 px & 512 px \\
    \midrule
    RoboCasa & 293 & 586 & 47.15 & 47.72 & 6.68 & 6.86 & \textbf{17.22} & 16.31 \\
    \bottomrule
  \end{tabular}
  \tablenote{\textsuperscript{\dag} Each pair compares 224 and 512 pixels for both RGB and depth.}
\end{reporttable}

On these matched RoboCasa tasks, Astra~6.2 averaged 17.22 decisions per episode at 224 pixels and 16.31 at 512 pixels. Its mean gripper path per motion-producing cell differed by less than a centimetre. These results suggest that lower-resolution observations prompted additional decisions with little change in the distance covered between them.

  \subsubsection{Does a fresh image change the next movement?}\label{sec:feedback}

After the gripper approached the soup can, we shifted the can 30~mm to the left or right. When given an updated image, Astra~6.2 adjusted accordingly---moving 33~mm left for the leftward shift and 29~mm right for the rightward shift. However, when given the outdated image from before the shift, it simply lowered the gripper straight down at the original spot. Even so, it still managed to lift the can in one of the two trials.

We tested Astra~6.2 and SOL~6.1 on three single-object LIBERO-PRO tasks. For each task, we started from the same state and shifted the target 30~mm in each direction. The reported target coordinates and gripper state were identical across image conditions. The models specified only the horizontal displacement of the next move, with wrist orientation held fixed.

Given updated images, Astra~6.2 and SOL~6.1 each chose the correct direction in all six shifted trials (Figure~\ref{fig:feedback}). With the same sequence of lowering, closing, and lifting, each model raised the target by at least 25~mm in six of six trials with updated images and two of six with earlier images.

\textbf{These results suggest that once the gripper is close to the object, the models use a fresh image to steer their next small movement toward the object's new position.} By relying on visual feedback during these small movements, the models may be able to compensate for a biased initial estimate of the target's position.

\reportbreak

\begin{paperfigure}
  \vspace*{8bp}
  \includegraphics[width=.97\linewidth]{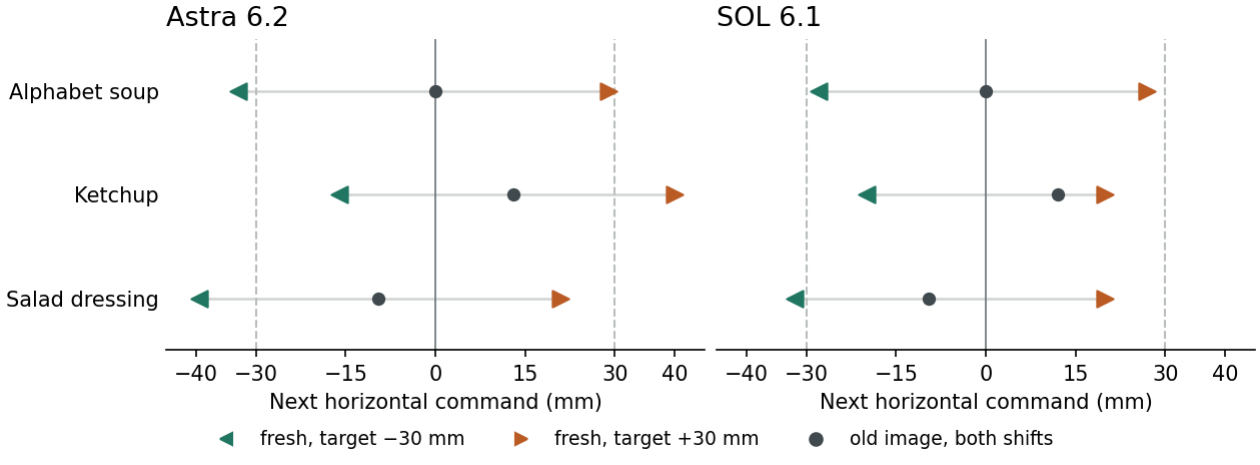}\par
  \caption{The triangles show the first horizontal command after each target shifted 30~mm to the left or right. The dot shows the command from the earlier image, which was identical for both shifts. With updated images, each model chose the correct direction in all six trials.}\label{fig:feedback}
\end{paperfigure}

  \section{Related Work}

\textbf{Robot control.} SayCan combines a language model's skill preferences with estimates of which skills the robot can execute~\citep{R15}. ProgPrompt describes actions in a program-like prompt. In Code as Policies and HexaShell, the model writes executable control code~\citep{R16,R1,R6}. Other systems learn from robot observations. PaLM-E incorporates sensor data into a language model, and RT-1 learns control from demonstrations~\citep{R17,R18}. RT-2 and OpenVLA train vision-language models to generate robot actions. VIMA takes multimodal task prompts~\citep{R19,R20,R21}. In our experiments the model keeps its action tools as we vary the observations it uses to select a target.

\textbf{Target localization.} Transporter Networks uses spatial correspondences in images to select manipulation actions. CLIPort combines semantic features for object selection with spatial features for localization~\citep{R22,R23}. RoboPoint predicts points of interaction in images, and VoxPoser builds 3D maps for motion planning~\citep{R4,R5}. PerAct represents space with RGB-D voxels, RVT uses virtual views, and 3D Diffusion Policy uses point clouds~\citep{R24,R25,R26}. In our RGB-only condition the target remains visible, and the model estimates its location from the images.

\textbf{Visual feedback.} Levine et al. learned to guide a gripper from monocular images without explicit camera calibration. Morrison et al. updated a grasp from successive depth images as the object moved~\citep{R12,R13}. Diffusion Policy predicts a sequence of actions and replans as observations arrive~\citep{R14}. Inner Monologue feeds observations into a language planner. PIVOT refines action proposals drawn on an image~\citep{R2,R3}. We measure the distance the gripper travels before the model can~choose~its~next~action.

\textbf{Changes in the task and the scene.} RLBench covers many manipulation tasks, CALVIN tests chains of language instructions, and ManiSkill2 varies objects within task families~\citep{R29,R30,R31}. The Colosseum varies camera pose, lighting, object properties, and distractors. Colosseum V2 compares models across task distributions and robot morphologies~\citep{R32,R33}. Domain randomization varies training images to aid transfer. SPARTN pairs synthesized wrist-camera views with corrective actions~\citep{R28,R27}. In our noise experiments, the cameras stay in place while we perturb the coordinates or calibration that the model reads.

\end{discussiontext}
\reportbreak
\section{Discussion and Recommendations}\label{sec:future}

\subsection{Which pretraining data might teach a model to switch from long reaches to~fine~adjustments?}

When the gripper is far from a target, a long movement can cover most of the distance. Close to the object, the remaining adjustment may be only a few millimetres. We looked for demonstrations that show both phases in the same reach.

\textbf{A coarse approach and a fine adjustment in DROID.} A teleoperator guides the gripper toward a wrapped snack bar. In six consecutive 0.4-second intervals before the fingers close, the gripper moves \textbf{31.4, 24.1, 12.1, 6.9, 5.2, and 3.5~mm}. It initially descends almost straight toward the table. Once the bar is between the fingers, the smaller movements have a sideways component. The viewing angle and timestamps let a learner associate the change in motion with what the operator could see near the object.

\textbf{A hand-held example in UMI.} In a lab demonstration, a person brings a gripper up to a cup and closes the fingers around it. Across six equal intervals of about 0.4 seconds, the gripper moves 91.0, 47.8, 30.1, 19.6, 12.6, and 5.2~mm. The median falls from \textbf{47.8~mm to 12.6~mm}.

\textbf{Starting a second drag in \href{https://opencua.xlang.ai/}{OpenCUA}.} Desktop demonstrations offer a way to study which action follows a new observation. In the VS Code example, the operator starts a second drag from the divider's new location, and that second drag actually travels farther than the first. For examples of a reach that becomes finer near its target, the two manipulation sequences above give~direct~measurements.

\subsubsection{How common are coarse-to-fine reaches in demonstration data?}

In the five UMI releases, movement became shorter near the first gripper closure in 865 of 1,453 measurable demonstrations (59.5\%). We used a stricter criterion to count a coarse approach followed by fine adjustment. We split the 2.4 seconds before closure into six equal intervals and compared their net gripper displacements. The median over the first three intervals had to be at least 20~mm. The median over the last three had to be 1--15~mm and at most half the earlier value. Only 25 of the 1,453 UMI reaches (1.72\%) met all three conditions. A looser threshold raised the share to 4.68\%.

\begin{reporttable}{11}{Frequency of coarse-to-fine reaches in the sampled demonstrations.}
\numericformat
  \begin{tabular}{F{.35}C{.325}C{.325}}
    \toprule
    \rowhead{Demonstration source} & \thd{First closure} & \thd{Any closure} \\
    & Hits / measurable episodes & Hits / all episodes \\
    \midrule
    UMI (five releases) & 25/1,453 (1.72\%) & 109/2,543 (4.29\%) \\
    DROID (100-episode subset) & \textbf{15/84 (17.86\%)} & \textbf{31/100 (31.00\%)} \\
    LIBERO-Object (three tasks) & 2/129 (1.55\%) & 4/150 (2.67\%) \\
    \bottomrule
  \end{tabular}
  \tablenote{At the first closure, the denominator is the number of measurable episodes. The full-episode search includes both hands and any 2.4-second window in the last 3 seconds before each closure. Its denominator is all sampled demonstrations, counted once each.}
\end{reporttable}

At the first gripper closure (Table~\ref{tab:11}), coarse-to-fine reaches appeared in 17.86\% (15/84) of measurable episodes in the public \href{https://huggingface.co/datasets/lerobot/droid_100/tree/87301a2d2e99340e2010c9ef0f1d8e780b08aaf9}{100-episode DROID subset}, compared with just 1.72\% (25/1,453) in UMI and 1.55\% (2/129) across three sampled LIBERO-Object tasks. In desktop data (5,000 AgentNet Ubuntu demos), 148 episodes contained two consecutive drags with an intervening observation. None met our strict refinement rule and only 5 (3.38\%) passed a looser filter (including file or slider switches). \textbf{Taken together, these numbers suggest that DROID may hold a much richer supply of this kind of generalizable visual-correction data, whereas UMI and CUA datasets largely lack it---possibly because teleoperation better combines human judgment with how a robot~arm~actually~moves.}

\reportbreak

\subsection{Fine-tune on recovery from spatial errors}

For supervised fine-tuning (SFT), we propose retaining reaches that begin from an inaccurate target estimate. A useful example includes the off-center reach, the image returned after the move, and an action that reduces the visible error. The same sequence can be collected through distillation. Give a teacher the noisy estimate and the camera views that the student will receive, then record how it corrects the reach. In our soup-can test, the can was shifted in opposite directions while the reported coordinates stayed unchanged, so the model had to rely on the camera image to correct in~the~right~direction.

\subsection{Include feedback-guided sequences in mid-training and pretraining}

We propose increasing the share of complete reaches in mid-training and pretraining. Each example would retain the images and actions from the initial approach through the smaller adjustments before closure. Direct, one-move grasps should also be represented, so that the model also sees when it can reach the object in one go. At a fixed training budget, we would vary the fraction of these sequences and test whether the model chooses an appropriate movement size on unfamiliar objects and camera setups, tracking both grasp recovery and the number of moves it needs. In practice, this also motivates collecting more DROID-like teleoperation data, which more naturally captures visually guided coarse-to-fine adjustments than hand-held or desktop demonstrations.

Moving a physical camera would further test how agents respond when the image itself changes as well as the calibration. Prior work on simulation evaluation distinguishes visual mismatches from differences in robot control~\citep{R34}. DROID contains demonstrations from a range of real settings~\citep{R35}, and Open X-Embodiment spans multiple robots~\citep{R36}. Testing across settings and robots would allow us to compare the success rates and computational costs of adaptation. \textbf{If collecting more real-world teleoperation data is costly, augmenting the available data with simulated demonstrations of recovery from noisy target estimates or camera calibration errors may yield comparable generalization across settings and robots.}

Finally, our findings point to an open question about scaling trends. Across our three simulated tasks, Astra was stronger than SOL on initial placement---its first estimate landed closer to a tested grasp point that successfully lifted the object---while both models subsequently corrected in the direction of a visible shift. Testing models of known sizes within one family would help establish whether initial spatial accuracy, visual correction, or both improve systematically with scale.

\section{Conclusion}

GPT-based robot-use agents can complete manipulation tasks with missing or biased target coordinates, and Astra~6.2 retained much of its performance when images lost detail. The Astra models achieved higher success rates than SOL under large position errors, though all three models used more simulator steps and tokens as the bias grew. Understanding this robustness requires looking at how an agent revises its reach as well as where it first aims.

With explicit geometry removed, Astra~6.2 moved shorter distances between decisions. When we shifted an object after the gripper had approached, an updated view let both Astra~6.2 and SOL steer their next movement toward it and lift it more often. This pattern---taking smaller steps and correcting from updated views---may help explain why GPT-based robot-use agents can still complete manipulation tasks even when target coordinates are missing or biased. These results suggest that evaluations should measure how well agents recover from an initial error, and that training demonstrations should preserve what the agent saw between a misplaced~reach~and~its~correction.

\clearpage
\pdfbookmark[1]{References}{bibliography}
\markright{References}
\begingroup
\fontsize{9.35bp}{12.45bp}\selectfont
\setlength{\parskip}{0pt}
\setlength{\bibsep}{5.6bp}

\endgroup

\appendix
\renewcommand{\sectionmark}[1]{\markright{Appendix~\thesection}}
\section{Composer tools and prompts}\label{app:composer}

Composer extends HexaShell with tools the model calls from Python.

\textbf{Choosing a target.} The model can request current camera views and robot state with {\small\texttt{observe}}, then magnify a region of interest with {\small\texttt{inspect}}. With full geometry, {\small\texttt{project\_points}} uses depth and camera calibration to convert pixels the model selects into 3D surface points in world coordinates. The full-geometry and geometric-noise studies also offered {\small\texttt{triangulate}}, which estimates a 3D point when the model marks the same landmark in two calibrated views. The RGB-only condition withholds depth, calibration, and pixel-to-world queries. The model can still inspect images, read its gripper pose, and use the same motion tools.

\textbf{Moving the gripper.} {\small\texttt{move\_to}} uses the measured gripper pose to track an absolute position or a relative displacement. {\small\texttt{orientation}} computes a wrist orientation from the approach and finger-closing directions the model specifies. The model can also pull a handle along a chosen direction with {\small\texttt{grasp\_pull}} or set down a held object with {\small\texttt{place\_release}}. In the full-geometry, RGB-only, and geometric-noise studies, {\small\texttt{align\_pose}} computes the wrist pose needed to bring a point on a held object to a chosen location.

For example, to pick up a bowl by its rim, the model supplies two 3D points to {\small\texttt{grasp\_rim}}, one at the bowl's center and one on its rim. The tool orients the fingers to pinch across the rim and calls {\small\texttt{grasp\_lift}} with a closure point just below the edge. The gripper approaches from above, descends with its fingers open, closes, and lifts. The tool returns images, a record of the phases executed, and the number of simulator steps used. The model can then check whether the bowl moved with the gripper and adjust its next command.

The full-geometry and RGB-only conditions used the same task instructions and action limits. The archived \href{https://qingxiangzhu0618.github.io/Geometry-robustness-blog/paper/prompts/composer-full.txt}{\textit{full-geometry prompt}} and \href{https://qingxiangzhu0618.github.io/Geometry-robustness-blog/paper/prompts/composer-rgb.txt}{\textit{RGB-only prompt}} list the tools available in each condition.

\end{document}